\documentclass[10pt,twocolumn,letterpaper]{article}

\usepackage{cvpr}              
\definecolor{cvprblue}{rgb}{0.21,0.49,0.74}
\usepackage[pagebackref,breaklinks,colorlinks,allcolors=cvprblue]{hyperref}

\usepackage{multicol,multirow}
\usepackage{pifont}
\newcommand{\cmark}{\ding{51}} 
\newcommand{\xmark}{\ding{55}}

\def\confName{CVPR}
\def\confYear{2027}

\title{LeanWAM: Lean Imagination for Efficient World Action Model Training}

\author{Ruonan Yu$^1$, Junyi Hu$^2$, Zigeng Chen$^1$, Zhenxiong Tan$^1$, Heshuai Li$^2$, \\ Weihao Yu$^2$, Songhua Liu$^{3\,*}$, Xinchao Wang$^1$\thanks{Corresponding authors.} \\
\textsuperscript{1}National University of Singapore 
\textsuperscript{2}Peking University\\
\textsuperscript{3}School of Artificial Intelligence, Shanghai Jiao Tong University \\
{\tt\small ruonan@u.nus.edu, liusonghua@sjtu.edu.cn, xinchao@nus.edu.sg}\\
\url{https://github.com/Lexie-YU/LeanWAM}
}

\begin{document}
\maketitle
\begin{abstract}
World action models~(WAMs) typically leverage pretrained video generation backbones to couple robot action prediction with future visual dynamics modeling, enabling policies to anticipate how the environment may evolve. Although WAMs differ in how predicted futures are used at inference, future visual prediction remains a common training objective that encourages the model to learn how the scene may evolve from the current observation. We argue that, since scene evolution is inferred from the current observation and the observation stream is already updated throughout the video backbone to support action prediction, future tokens can leverage its progressively refined representations through attention to predict future frames without being updated at every layer. However, existing WAMs largely inherit full-depth future-token processing from pretrained video generators, incurring substantial training cost. Building on this insight, we introduce LeanWAM, an efficient imagination framework that employs boundary-anchored sparse depth routing to enable asymmetric computation within a shared backbone. LeanWAM preserves the original video prediction objective and supervision while substantially reducing training cost. Experiments across three action-future coupling schemes, including joint prediction, inverse-dynamics modeling, and representation-only designs, on LIBERO, RoboTwin 2.0, and real-world robotic manipulation tasks show that LeanWAM can reduce the computational cost of training by up to 2.04$\times$ while improving task success.
\end{abstract}    
\section{Introduction}
\label{sec:introduction}
World action models~(WAMs)~\cite{du2023learning,ye2026world,du2024video,kim2026cosmos,guo2024prediction,ni2026gigaworld,ko2024learning} have become a promising paradigm for robot learning by leveraging pretrained video generation backbones to couple action prediction with future visual modeling.
Existing WAMs mainly differ in how they leverage predicted futures during inference,
including joint prediction~\cite{wu2024unleashing,cheang2024gr,zhu2025unified,ye2026world,kim2026cosmos,bi2026motus,team2026motubrain}, inverse-dynamics modeling~\cite{du2023learning,tian2025predictive,hu2024video,pai2025mimic,ma2026dit4dit,li2026causal}, and representation-only variants~\cite{yuan2026fast,li2026light,ni2026gigaworld,ma2026faster} that omit future generation at inference.
Despite these differences, they share a common reliance on future visual prediction during training~\cite{cui2026does,yuan2026fast}. 
Predicting how the scene evolves from the current observation encourages models to learn environment dynamics, providing a foundation for reasoning about the consequences of actions.

However, this reliance on future prediction introduces substantial training overhead~\cite{yu2026vision}. Existing WAMs~\cite{li2026causal,ye2026world,yuan2026fast,ni2026gigaworld,kim2026cosmos} follow the training computation pattern of conventional video generation models~\cite{wan2025wan,hong2022cogvideo}, processing both observation and future-frame tokens through every backbone layer.
Future-frame tokens make up most of the video sequence, making their full-depth processing a major contributor to training cost.
Such an allocation is well justified in video generation, where every generated frame is part of the final output. In WAMs, however, the same computation pattern has largely been adopted, 
but its necessity in WAMs has rarely been examined. Although future frames correspond to different time steps, they are predicted from the same observation and rely on shared scene information, including objects, spatial relationships, task context, and likely dynamics. This information is progressively refined in the observation stream throughout the backbone to support action prediction. Processing future tokens at every layer may therefore repeat much of this refinement.
Existing methods reduce WAM training costs using smaller backbones~\cite{li2026light,yang2026lila}, compressed targets such as downsampled video latents~\cite{li2026light} or compact feature targets~\cite{yu2026vision}, or latent dynamics learned without pixel reconstruction~\cite{yang2026lila,lei2026dele}. While improving efficiency, these methods may limit model capacity or weaken the future-prediction supervision that makes co-training valuable.

\begin{figure*}[t]
  \centering
   \includegraphics[width=\linewidth]{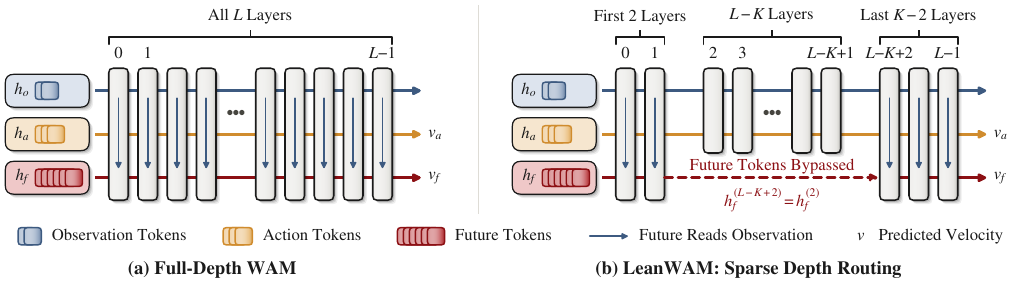}
   \caption{Overview of LeanWAM. (a) In a full-depth WAM, observation tokens $h_o$, action tokens $h_a$ and future tokens $h_f$ all pass through every one of the $L$ backbone layers, and the future tokens read the observation tokens at every layer. (b) LeanWAM keeps observation and action tokens at full depth and routes future tokens through only $K$ layers: the first two and the last $K-2$. In the $L-K$ layers in between, future tokens are left out of the computation and carried unchanged, $h_f^{(L-K+2)}=h_f^{(2)}$. They rejoin at layer $L-K+2$, where they read observation representations refined by all the bypassed layers. $v_a$ and $v_f$ denote the predicted velocities of actions and future frames. The routing adds no parameters and is applied in the same way during training and inference.}
   \label{fig:method}
\end{figure*}

We argue that this cost can be reduced without such trade-offs: future tokens can leverage the observation representations progressively refined throughout the backbone to predict future frames without being updated at every layer.
Building on this insight, we introduce LeanWAM, an efficient imagination framework enabling asymmetric computation within a shared backbone via boundary-anchored sparse depth routing. Observation and action tokens retain full-depth processing, whereas future tokens are anchored to the backbone boundaries, participating only in the first and last few layers, rejoining the observation stream near the output to leverage its refined representations.
This design substantially reduces the processing depth of future tokens while preserving the backbone architecture, prediction target, and training objective. By modifying only the layer-wise processing of future tokens, LeanWAM accommodates different uses of future prediction across WAM paradigms. We evaluate LeanWAM across representation-only learning, joint prediction, and inverse-dynamics modeling on LIBERO~\cite{liu2023libero} and RoboTwin 2.0~\cite{chen2025robotwin}, complemented by real-world robot experiments. LeanWAM achieves up to a 2.04$\times$ reduction in training GFLOPs while matching or improving the task success rates of the corresponding baseline WAMs.
Our contributions are as follows:
\begin{itemize}
    \item We reveal a structural mismatch in the uniform-depth processing inherited from video generation, showing that future tokens can build on observation representations refined for action prediction, enabling future imagination with substantially less computation.
    \item We introduce LeanWAM, which enables asymmetric computation through boundary-anchored sparse depth routing within a shared backbone, preserving the backbone architecture, prediction target, and training objective without introducing additional parameters.
    \item We demonstrate the effectiveness of LeanWAM across diverse WAM paradigms on LIBERO, RoboTwin 2.0, and real-world robotic tasks, achieving up to 2.04$\times$ reduction in training GFLOPs while maintaining or improving task success rates. Further analyses highlight the importance of boundary-layer placement.
\end{itemize}

\section{Related Works}
\subsection{Vision-Language-Action Models}
Vision-language-action~(VLA) models adapt pretrained vision-language backbones for robotic control, predicting actions from visual observations and language instructions.
Early methods RT-2~\cite{brohan2023rt} and OpenVLA~\cite{kim2024openvla} predict discrete action tokens, while $\pi_0$, $\pi_{0.5}$, DexVLA~\cite{wen2025dexvla}, and GR00T N1~\cite{bjorck2025gr00t} adopt diffusion or flow-based methods for continuous action generation. Gemini Robotics~\cite{team2025gemini}, LingBot-VLA~\cite{wu2026pragmatic}, and $\pi_{0.7}$ further advance cross task and embodiment generalization. FAST~\cite{pertsch2025fast}, OpenVLA-OFT~\cite{kim2025fine}, SmolVLA~\cite{shukor2025smolvla}, and StarVLA-$\alpha$~\cite{ye2026starvla} explore efficient action representations, fine-tuning, and policy architectures.
\subsection{World Action Models}
World action models~(WAMs) integrate future visual prediction with robotic action learning and can be divided into three paradigms based on how predicted futures are used at inference.
Inverse dynamics model-based WAMs, including UniPi~\cite{du2023learning}, Seer~\cite{tian2025predictive}, Video Prediction Policy~\cite{hu2024video}, mimic-video~\cite{pai2025mimic}, DiT4DiT~\cite{ma2026dit4dit}, and LingBot-VA~\cite{li2026causal}, 
predict future observations or visual representations before inferring actions. Joint WAMs, including GR-1~\cite{wu2024unleashing}, GR-2~\cite{cheang2024gr}, Unified World Models~\cite{zhu2025unified}, DreamZero~\cite{ye2026world}, Cosmos Policy~\cite{kim2026cosmos}, Motus~\cite{bi2026motus}, and MotuBrain~\cite{team2026motubrain}, jointly predict future visuals and actions, with recent methods using pretrained video diffusion models and heterogeneous robot and human data. Representation-only WAMs, including Fast-WAM~\cite{yuan2026fast}, Light-WAM~\cite{li2026light}, and GigaWorld-Policy~\cite{ni2026gigaworld}, use future visual prediction during training but predict actions without explicit future video generation at inference. 

\subsection{Efficient World Action Models}
Recent works have explored WAM inference acceleration. Fast-WAM~\cite{yuan2026fast} removes future video generation at inference, while Efficient-WAM~\cite{li2026efficient} uses a compact video expert, sparse future latents, and asymmetric denoising schedules. Faster-WAM~(Zhao \textit{et al.})\cite{zhao2026faster} reuses precomputed future representations through sparse video-action interactions. Faster-WAM~(Ma \textit{et al.})\cite{ma2026faster} uses a single-layer action expert attending to multiple video backbone layers. ForeWAM~\cite{huang2026foresight} enables implicit future conditioning without frame generation, while Sparse-WAM~\cite{xie2026sparse} and CF-Prune~\cite{kim2026complementary} selectively process action-relevant future tokens.
Despite inference-side optimizations, future visual prediction remains costly during training. Light-WAM~\cite{li2026light} reduces video co-training costs using a compact video backbone and downsampled latent prediction, while MiniWAM~\cite{chen2026miniwam} learns compact predictive targets to reduce future modeling tokens. LeWAM~\cite{fang2026lewam} avoids explicit visual reconstruction by learning latent dynamics through a joint-embedding architecture. Rather than shrinking the backbone or compressing prediction targets, we focus on layer-wise future-token computation, allowing future tokens to access refined observation representations without updates at every intermediate layer.

\section{Method}

\begin{figure*}[t]
  \centering
   \includegraphics[width=\linewidth]{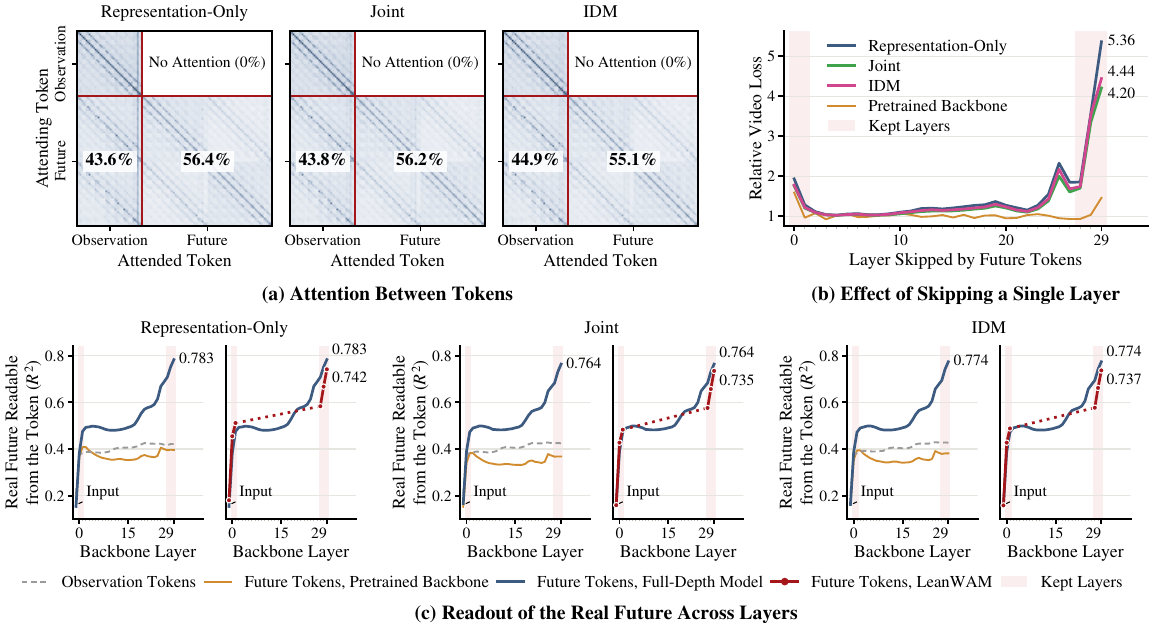}
   \caption{Analysis of future-token processing on LIBERO. (a) Attention between video tokens in full-depth models, averaged over heads, layers, clips, and noise levels. Rows represent attending tokens and columns represent attended tokens. Numbers indicate the fraction of future-token attention allocated to observation and future tokens. (b) Relative video loss when future tokens skip a single backbone layer of the full-depth model~(1.0 $=$ unchanged), with the pretrained backbone shown for comparison. (c) Linear readout~($R^2$) of the ground-truth future from token representations after each layer. In each pair, the left panel shows the full-depth model and the right panel shows LeanWAM. Dotted segments indicate layers bypassed by future tokens. Shaded regions mark the layers kept for future tokens.}
   \label{fig:analysis}
\end{figure*}

\subsection{Preliminary}
\label{sec:preliminary}
Given the current visual observation $o$, proprioceptive state $s$, and language instruction $l$, we consider WAMs that learn future visual prediction and robotic action generation through flow matching. Let $z_{1:T}$ denote the future video latents encoded by the pretrained video VAE with $T$ temporal positions, $z_0$ the latent of the observation $o$, which remains noise-free, and $a_{1:H}$ the corresponding action chunk of horizon $H$.

For each target $x \in \{z_{1:T}, a_{1:H}\}$, the corresponding noisy sample is given by $x_\sigma = (1-\sigma)x + \sigma\epsilon$, where $\epsilon \sim \mathcal{N}(0,I)$ and $\sigma \in [0,1]$, and the model learns to predict the velocity $u = \epsilon - x$.
Here, the video and action streams use independently sampled noise and noise levels, denoted by $(\epsilon_z,\sigma_z)$ and $(\epsilon_a,\sigma_a)$, respectively. Let $v_\theta^z$ and $v_\theta^a$ denote the predicted velocities for the two streams, the model is trained with the objective:
\begin{equation}
\begin{aligned}
    \mathcal{L}_{\mathrm{FM}} = \mathbb{E}\Big[w_z(\sigma_z)\big\|v_\theta^z-u_z\big\|_2^2 + w_a(\sigma_a)\big\|v_\theta^a-u_a\big\|_2^2\Big],
\end{aligned}
\end{equation}
where $w_z$ and $w_a$ are noise-level-dependent weighting functions, and each term is averaged over the elements of its target. 
At inference, samples are generated by integrating the predicted velocity from $\sigma=1$ to $\sigma=0$.

WAMs tokenize video latents and process them through an $L$-layer Transformer backbone coupled with an action expert. We refer to tokens derived from $z_0$ as observation tokens and those from $z_{1:T}$ as future tokens. Observation tokens attend only to observation tokens, while future tokens can attend to both. Across joint prediction, inverse dynamics modeling, and representation-only learning, future tokens are processed through all $L$ backbone layers during training.

\subsection{Sparse Depth Routing}
\label{sec:routing}
WAMs retain the uniform-depth computation pattern inherited from video generation, despite the distinct roles of observation and future tokens. Observation tokens progressively refine scene representations throughout the backbone, while future tokens rely on these representations to predict scene evolution. This asymmetry raises the question of whether future prediction requires equally deep processing of future tokens. Observation tokens do not attend to future tokens, allowing their representations to be refined independently. As shown in Fig.~\ref{fig:analysis} (a), future tokens in full-depth WAMs across all three paradigms attend substantially to observation tokens, particularly at corresponding spatial positions. Together, this attention structure and the observed patterns indicate a one-way dependence: future tokens can access observation representations refined without their participation.
Future-token updates serve different roles across backbone depth. 
Early updates establish representations from noisy future inputs, while the final layers integrate refined observation representations into final prediction.
As shown in Fig.~\ref{fig:analysis} (b), skipping the first layer or layers near the output causes greater increases in video loss than skipping most intermediate layers. This pattern is less pronounced in the pretrained backbone. Fig.~\ref{fig:analysis} (c) shows that future information linearly decoded from observation tokens remains relatively stable across depth, while its readout from future tokens increases in the initial layers and progressively through deeper layers. This contrast implies that future tokens develop predictive representations rather than simply copying information from observation tokens. Notably, with only a few updates near the backbone boundaries, LeanWAM achieves final readout scores close to those of full-depth WAMs, suggesting that future tokens can capture much of the future information by accessing refined observation representations without being updated at every layer.

We therefore introduce \emph{sparse depth routing}, which retains full-depth processing for observation and action tokens while updating future tokens only at a subset of backbone layers $\mathcal{S}\subseteq\{0,\ldots,L-1\}$, with $|\mathcal{S}|=K$. At layers outside $\mathcal{S}$, future tokens bypass the backbone computation and are carried forward unchanged. This design leaves the backbone weights and architecture unchanged and introduces no additional parameters.

\subsection{Boundary-Anchored Layer Selection}
\label{sec:layer_selection}
Sparse depth routing leaves open which $K$ layers constitute $\mathcal{S}$. Early layers establish future-token representations from noise-corrupted inputs, while the final layers incorporate refined observation representations into features used for velocity prediction. These complementary roles motivate retaining future-token updates at boundary of backbone, consistent with the layer-wise sensitivity observed in Sec.~\ref{sec:routing}.

Specifically, we anchor the $K$ kept layers at the two boundaries of the backbone, retaining the first two and the last $K-2$ layers, \textit{i.e.}, $\mathcal{S}_K = \{0,1\} \cup \{L-K+2,\ldots,L-1\}$.
Between these two boundaries, observation and future tokens follow different update paths. 

\begin{table*}[ht]
\caption{Results on RoboTwin 2.0. Success rate~(\%) averaged over 50 tasks in the clean and randomized settings. Fast-WAM, Joint-WAM and IDM-WAM are reported at full depth and with LeanWAM~($K=5$).}
\label{tab:robotwin}
\begin{center}  
\begin{tabular}{l|c|cc|c}
\toprule
\midrule
\bf Method/Setting & \bf Embodied Pretrained & \bf Clean & \bf Random & \bf Average\\
\midrule
\multicolumn{5}{c}{\textit{VLA Models}}\\
\midrule
$\pi_0$ & \cmark & 65.92 & 58.40 & 62.2\\
$\pi_{0.5}$ & \cmark & 82.74 & 76.76 & 79.8\\
\midrule
\multicolumn{5}{c}{\textit{WAMs}}\\
\midrule
GigaWorld-Policy & \cmark & 86.36 & 85.04 & 85.7\\
Motus & \cmark & 88.66 & 87.02 & 87.8\\
Motus~(From Wan2.2) & \xmark & 77.56 & 77.00 & 77.3\\
LingBot-VA & \cmark & 92.90 & 91.50 & 92.2\\
LingBot-VA~(From Wan2.2) & \xmark & 80.60 & - & 80.6\\
\midrule
Fast-WAM & \xmark & 91.88 & 91.78 & 91.8\\
\bf w/ LeanWAM & \xmark & \bf 93.38 & \bf 93.20 & \bf 93.3\\
\midrule
Joint-WAM & \xmark & 90.84 & 90.32 & 90.6\\
\bf w/ LeanWAM & \xmark & \bf 92.02 & \bf 92.36 & \bf 92.2\\
\midrule
IDM-WAM & \xmark & 91.16 & 91.34 & 91.3\\
\bf w/ LeanWAM & \xmark & \bf 92.16 & \bf 91.90 & \bf 92.0 \\
\midrule
\bottomrule
\end{tabular}
\end{center}
\end{table*}

Under sparse depth routing, observation and future tokens follow different update paths. As described in Sec.~\ref{sec:preliminary}, observation tokens attend only within the observation stream, and their updates take the form
\begin{equation}
    h_o^{(\ell+1)} = B_\ell^{o}\big(h_o^{(\ell)}\big), \quad \ell=0,\ldots,L-1,
\label{eq:obs}
\end{equation}
where $B_\ell^{o}$ denotes the observation-token computation within the $\ell$-th backbone layer. These updates are independent of future-token processing and remain unchanged under sparse depth routing. In contrast, future tokens are updated as
\begin{equation}
    h_f^{(\ell+1)} =
    \begin{cases}
        B_\ell^{f}\big(h_o^{(\ell)}, h_f^{(\ell)}\big), & \ell \in \mathcal{S}_K,\\
        h_f^{(\ell)}, & \ell \notin \mathcal{S}_K,
    \end{cases}
\label{eq:routing}
\end{equation}
where $B_\ell^{f}$ denotes the future-token computation within the $\ell$-th layer. At a bypassed layer, future tokens take no part in attention, neither attending to other tokens nor being attended to. They therefore remain unchanged across the $L-K$ bypassed layers, while observation tokens continue to be refined through them:
\begin{equation}
\begin{aligned}
    h_f^{(L-K+2)} &= h_f^{(2)},\\
    h_o^{(L-K+2)} &= \big(B_{L-K+1}^{o} \circ \cdots \circ B_{2}^{o}\big)\big(h_o^{(2)}\big).
\end{aligned}
\label{eq:jump}
\end{equation}
When future tokens rejoin the backbone, they can thus interact with observation representations that have undergone $L-K$ additional updates. The three token types are processed at different depths,
\begin{equation}
    d_o = d_a = L, \qquad d_f = K \ll L.
\label{eq:depth}
\end{equation}
Action tokens are updated at every layer, and what they attend to depends on the paradigm~(Sec.~\ref{sec:paradigms}).

\subsection{Consistent Routing Across WAM Paradigms}
\label{sec:paradigms}
Following Eq.~\ref{eq:jump}, the final kept layers are trained on future-token representations that bypass the intermediate layers. Restoring full-depth processing at inference would therefore introduce a training-inference mismatch. We thus apply the same routing at inference in every paradigm that processes future tokens at inference time.

LeanWAM preserves how each WAM paradigm uses future prediction. In \emph{Representation-Only} learning, action tokens attend only to observation tokens $h_o^{(\ell)}$, and routing applies only during training, as future tokens are omitted at inference. In \emph{Joint} prediction, future video and actions are denoised together, with action tokens accessing $h_f^{(\ell)}$ only for $\ell \in \mathcal{S}_K$. 
In \emph{Inverse Dynamics Modeling}~(IDM), action tokens attend only to a separate conditioning video $\bar{h}$. During training, $\bar{h}$ is derived from the ground-truth video, with optional noise perturbation to its future latents, and processed through all $L$ backbone layers. Meanwhile, future tokens in the video-generation branch are denoised according to Eq.~\ref{eq:routing}. At inference, future video is first generated using the same sparse routing, then used as $\bar{h}$ and processed through all $L$ layers to condition action prediction.

\begin{table*}[ht]
\caption{Results on LIBERO. Success rate~(\%) on the four suites~(Spatial, Object, Goal and Long) and their average. Fast-WAM, Joint-WAM and IDM-WAM are reported at full depth and with LeanWAM~($K=5$).}
\label{tab:libero}
\begin{center}  
\begin{tabular}{l|c|cccc|cccccccc}
\toprule
\midrule
\bf Method/Setting & \bf Embodied Pretrained & \bf Spatial & \bf Object & \bf Goal & \bf Long & \bf Average\\
\midrule
\multicolumn{7}{c}{\textit{VLA Models}}\\
\midrule
OpenVLA & \cmark & 84.7 & 88.4 & 79.2 & 53.7 & 76.5\\
OpenVLA-OFT & \cmark & 97.6 & 98.4 & 97.9 & 94.5 & 97.1\\
$\pi_0$ & \cmark & 96.8 & 98.8 & 95.8 & 85.2 & 94.1\\
$\pi_{0.5}$ & \cmark & 98.8 & 98.2 & 98.0 & 92.4 & 96.9\\
\midrule
\multicolumn{7}{c}{\textit{WAMs}}\\
\midrule
LingBot-VA & \cmark & 98.5 & 99.6 & 97.2 & 98.5 & 98.5\\
Motus & \cmark & 96.8 & 99.8 & 96.6 & 97.6 & 97.7\\
Cosmos-Policy & \xmark & 98.1 & 100.0 & 98.2 & 97.6 & 98.5\\
\midrule
Fast-WAM & \xmark & 98.2 & 100.0 & 97.0 & 95.2 & 97.6 \\
\bf w/ LeanWAM & \xmark & \bf 97.6 & \bf 100.0 & \bf 97.8 & \bf 95.6 & \bf 97.8\\
\midrule
Joint-WAM & \xmark & 99.6 & 99.4 & 98.2 & 96.8 & 98.5\\
\bf w/ LeanWAM & \xmark & \bf 99.0 & \bf 99.6 & \bf 98.4 & \bf 96.8 & \bf 98.5\\
\midrule
IDM-WAM & \xmark & 98.8 & 97.8 & 97.8 & 97.6 & 98.0\\
\bf w/ LeanWAM & \xmark & \bf 99.0 & \bf 100.0 & \bf 97.8 & \bf 97.8 & \bf 98.7\\
\midrule
\bottomrule
\end{tabular}
\end{center}
\end{table*}

\begin{table}[ht]
\caption{Success counts of real-world experiments on Franka Research 3. Each model is evaluated over 25 trials per task.}
\label{tab:real_robot}
\begin{center}  
\resizebox{\linewidth}{!}{
\begin{tabular}{l|ccc|ccc|ccc}
\toprule
\midrule
\bf Task & Fast-WAM & \bf w/ LeanWAM\\
\midrule
\bf Produce in Basket~(25) & 25 & \bf 25 \\
\bf Block Stack~(25) & 18 & \bf 16 \\
\bf Bracket Flip~(25) & 13 & \bf 16 \\
\midrule
\bf Summary~(75) & 56 & \bf 57\\
\midrule
\bottomrule
\end{tabular}
}
\end{center}
\end{table}

\section{Experiments}
\subsection{Experimental Settings}
\paragraph{Datasets and Benchmarks.} 
We evaluate LeanWAM on two simulation benchmarks and three real-world robotic tasks. LIBERO~\cite{liu2023libero} comprises four suites~(Spatial, Object, Goal, and Long), each containing 10 tasks evaluated over 50 trials~(2{,}000 episodes total). RoboTwin 2.0~\cite{chen2025robotwin} includes 50 bimanual tasks, with 100 trials per task in each of the clean and randomized settings~(10{,}000 episodes total). We report per-suite success rates on LIBERO and per-setting success rates on RoboTwin 2.0, along with their averages. For real-world evaluation, we use a Franka Research 3 robot for three tasks: \textit{Produce in Basket}~(``Put the produce in the basket.''), \textit{Block Stack}~(``Place the red block on top of the blue block.''), and \textit{Bracket Flip}~(``Turn the white plastic bracket upside down.''), with 200 training demonstrations and 25 evaluation trials per task.

\paragraph{Baselines.}
We evaluate LeanWAM across three representative WAM paradigms, namely Representation-Only, Joint, and IDM. For each paradigm, we compare LeanWAM with its corresponding full-depth WAM~(Fast-WAM~\cite{yuan2026fast}, Joint-WAM, and IDM-WAM, respectively) to validate the effect of sparse depth routing. We additionally compare against existing methods, including VLA models, e.g., OpenVLA~\cite{kim2024openvla}, OpenVLA-OFT~\cite{kim2025fine}, $\pi_0$, and $\pi_{0.5}$, and WAMs, e.g., LingBot-VA~\cite{li2026causal}, Motus~\cite{bi2026motus}, GigaWorld-Policy~\cite{ni2026gigaworld}, and Cosmos-Policy~\cite{kim2026cosmos}, to provide a broader performance comparison.

\paragraph{Implementation Details.}
We use pretrained Wan2.2-TI2V-5B~\cite{wan2025wan} for the video branch. The action expert has the same Transformer architecture as the video branch but a smaller hidden dimension of $d_a=1024$, with around 1B parameters, following Fast-WAM~\cite{yuan2026fast}.
The model is trained to predict future frames and 32-step action chunks using flow matching. At inference, actions are generated with 10 denoising steps.
LeanWAM uses the same training data, optimization settings, and number of training steps as its corresponding full-depth WAM, differing only in future-token routing without adding parameters. Unless stated otherwise, we use $K=5$, \textit{i.e.}, $\mathcal{S}_5=\{0,1,27,28,29\}$, across all three paradigms. Additional training and evaluation details are provided in the Appendix.

\begin{figure*}[t]
  \centering
   \includegraphics[width=\linewidth]{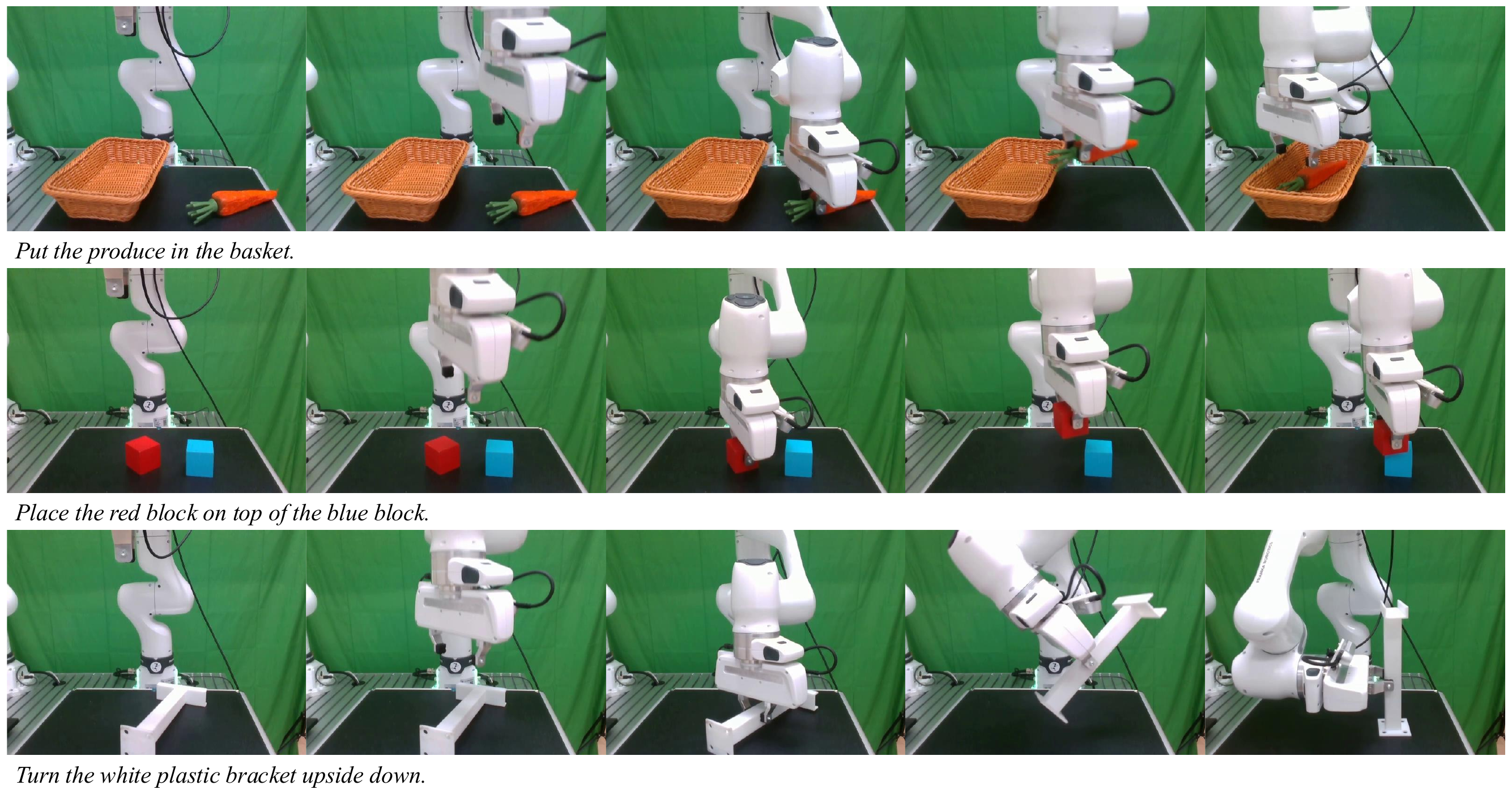}
   \caption{Visualization of real-world manipulation on the Franka Research 3. Key frames from LeanWAM rollouts for tasks Produce in Basket, Block Stack, and Bracket Flip.}
   \label{fig:realrobot}
\end{figure*}

\begin{figure*}[t]
  \centering
   \includegraphics[width=\linewidth]{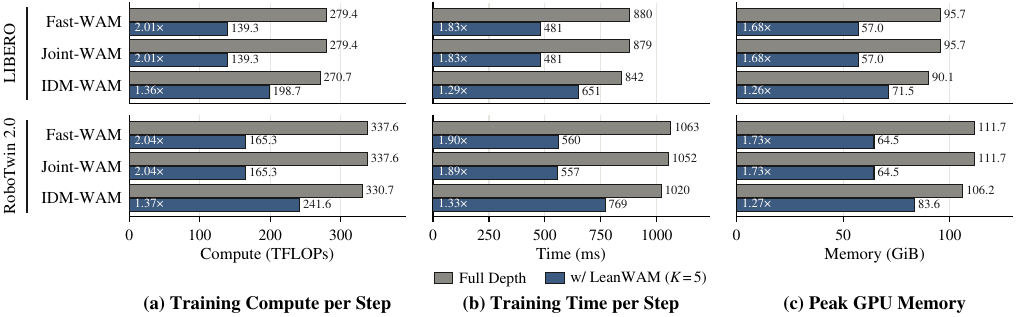}
   \caption{Training efficiency of LeanWAM. We compare full-depth WAMs with LeanWAM~($K=5$) across Fast-WAM, Joint-WAM, and IDM-WAM on LIBERO~(top) and RoboTwin 2.0~(bottom). (a) Training FLOPs per step~(TFLOPs). (b) Training time per step~(ms). (c) Peak GPU memory~(GiB). All measurements use a single NVIDIA H200 GPU with precomputed VAE latents. Within each paradigm, both models use the same batch size, 32 for Fast-WAM and Joint-WAM and 16 for IDM-WAM.}
   \label{fig:efficiency}
\end{figure*}

\subsection{Baseline Comparison}
\subsubsection{Results on Simulation Benchmarks}
To validate the effectiveness of LeanWAM, we apply it to three WAM paradigms: Representation-Only~(Fast-WAM), Joint~(Joint-WAM), and IDM~(IDM-WAM). Our evaluation covers two simulation benchmarks, LIBERO and RoboTwin 2.0. As shown in Tables~\ref{tab:robotwin} and~\ref{tab:libero}, the best-performing LeanWAM variants achieve the highest average success rates among the compared methods, reaching 98.7\% on LIBERO and 93.38\% and 93.20\% under the clean and randomized settings of RoboTwin 2.0, respectively, without embodied pretraining. Within each paradigm, LeanWAM matches or outperforms its corresponding full-depth WAM, while processing future tokens in only $K=5$ of the $L=30$ backbone layers. These results demonstrate the generalizability of LeanWAM across different WAM paradigms.

\begin{table*}[ht]
\caption{Results on different positions of kept layers. Success rate (\%) on RoboTwin 2.0 with $K=5$ kept layers at different depths~(Early, Mid, Late, and Boundary) of the $L=30$-layer backbone.}
\label{tab:abl_pos}
\begin{center}  
\resizebox{\linewidth}{!}{
\begin{tabular}{l|cc|c|cc|c|cc|c}
\toprule
\midrule
\multirow{2}{*}{\bf Kept Layers} & \multicolumn{3}{c}{\bf Representation-Only} & \multicolumn{3}{c}{\bf Joint} & \multicolumn{3}{c}{\bf IDM} \\
\cmidrule(lr){2-4}\cmidrule(lr){5-7}\cmidrule(lr){8-10}
& Clean & Random & Average & Clean & Random & Average & Clean & Random & Average \\
\midrule
Full~(Original) & 91.88 & 91.78 & 91.8 & 90.84 & 90.32 & 90.6 & 91.16 & 91.34 & 91.3\\
\midrule
Early & 78.32 & 85.44 & 81.9 & 81.42 & 78.78 & 80.1 & 71.36 & 66.84 & 69.1\\
Mid & 92.10 & 89.80 & 91.0 & 87.86 & 86.22 & 87.0 & 90.06 & 87.66 & 88.9\\
Late & 91.96 & 91.22 & 91.6 & 92.10 & 91.66 & 91.9 & 91.44 & 91.72 & 91.6\\
\midrule
\bf Boundary~(Ours) & \bf 93.38 & \bf 93.20 & \bf 93.3 & \bf 92.02 & \bf 92.36 & \bf 92.2 & \bf 92.16 & \bf 91.90 & \bf 92.0\\
\midrule
\bottomrule
\end{tabular}
}
\end{center}
\end{table*}

\begin{figure*}[t]
  \centering
   \includegraphics[width=\linewidth]{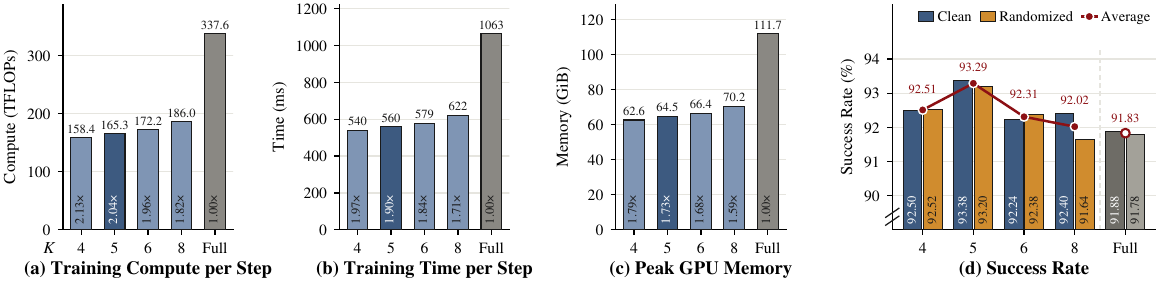}
   \caption{Results on different numbers of kept layers. LeanWAM applied to Representation-Only on RoboTwin 2.0 with $K\in\{4,5,6,8\}$, keeping layers 0 and 1 and the last $K{-}2$ layers. (a) Training compute per step (TFLOPs), (b) training time per step (ms) and (c) peak GPU memory (GiB), measured with a per-GPU batch of 32, (d) Success rate (\%). Full denotes full-depth Fast-WAM.}
   \label{fig:k_abl}
\end{figure*}

\subsubsection{Results on Real Robot Manipulation Tasks}
We further evaluate LeanWAM on a Franka Research 3 robot equipped with a fixed external camera and a wrist camera. We consider three manipulation tasks: \textit{Produce in Basket}, \textit{Block Stack}, and \textit{Bracket Flip}, with 200 demonstrations per task. We train LeanWAM ($K=5$) and the corresponding full-depth Fast-WAM using the same data and training settings, and evaluate both over 25 trials per task with matched object placements. As shown in Table~\ref{tab:real_robot}, LeanWAM succeeds in 57 of 75 trials, compared with 56 for full-depth Fast-WAM. Example rollouts are shown in Fig.~\ref{fig:realrobot}. These results show that LeanWAM maintains comparable performance in real-world robotic manipulation.

\subsubsection{Results on Training Efficiency}

We compare LeanWAM with full-depth WAMs on a single NVIDIA H200 GPU using matched batch sizes within each paradigm. We measure per-step FLOPs, training time, and peak GPU memory.
As shown in Fig.~\ref{fig:efficiency}, LeanWAM reduces FLOPs by 2.01 to 2.04$\times$, achieves a 1.83 to 1.90$\times$ speedup in training step time, and reduces peak memory by 1.68 to 1.73$\times$ for Fast-WAM and Joint-WAM. For IDM-WAM, the corresponding factors are 1.36 to 1.37$\times$, 1.29 to 1.33$\times$, and 1.26 to 1.27$\times$. IDM-WAM additionally processes a conditioning video through the full backbone for action prediction, 
while sparse routing applies only to future tokens in the video generation branch.

\subsection{Ablation Study}
We further investigate sparse depth routing by varying the placement and number of kept layers. We conduct these ablations on RoboTwin 2.0, following the same experimental settings as the main experiments unless otherwise stated.
\subsubsection{Results on Different Positions of Kept Layers}

As discussed in Sec.~\ref{sec:layer_selection}, early layers establish future-token representations, while late layers incorporate refined observation representations. We fix $K=5$ and compare four configurations: Early~($\{0,\ldots,4\}$), Middle~($\{13,\ldots,17\}$), Late~($\{25,\ldots,29\}$), and Boundary~($\{0,1,27,28,29\}$), across all three WAM paradigms, as shown in Table~\ref{tab:abl_pos}.
Early performs worst across all three paradigms, as future tokens stop updating at layer~4, preventing access to refined observation representations and future-frame supervision of deeper layers. Moving kept layers toward the output allows future tokens to access more refined representations while extending supervision to deeper layers. Boundary further outperforms Late, suggesting that retaining early layers to establish initial future-token representations is beneficial.

\subsubsection{Results on Different Numbers of Kept Layers}
We vary $K\in\{4,5,6,8\}$ for the representation-only paradigm, retaining the first two layers and selecting the rest from the end of the backbone. As shown in Fig.~\ref{fig:k_abl}, training cost increases approximately linearly with $K$, while success rates do not consistently improve. $K=5$ achieves the highest success rates. Increasing $K$ exposes more layers to future-frame denoising, which may interfere with observation refinement for action prediction. Notably, $K=4$ still outperforms full depth, with a 2.13$\times$ FLOPs reduction, 1.97$\times$ training speedup, and 1.79$\times$ memory reduction.
\section{Conclusion}
We presented LeanWAM, a training-efficient imagination framework tailoring computational depth to token roles via boundary-anchored sparse depth routing. Within a shared backbone, LeanWAM enables asymmetric computation: observation and action tokens retain full-depth processing, while future tokens update near the boundaries, rejoining the observation stream near the output to leverage refined representations. LeanWAM preserves video prediction objective without adding parameters and applies across three WAM paradigms. On LIBERO and RoboTwin 2.0, LeanWAM matches or improves full-depth performance while reducing training FLOPs by up to 2.04$\times$ at $K=5$. Real-world experiments further validate the effectiveness.


{
    \small
    \bibliographystyle{ieeenat_fullname}
    \bibliography{main}
}

\clearpage
\setcounter{page}{1}
\maketitlesupplementary

\appendix
\section{More Implementation Details}
\paragraph{Model Architecture.}
The video branch is initialized from Wan2.2-TI2V-5B~\cite{wan2025wan}, a 30-layer Transformer with hidden size 3072 and attention heads of dimension 128. The action expert has the same depth and head dimension, with hidden size 1024 and feed-forward size 4096, and is initialized following Fast-WAM~\cite{yuan2026fast}. Within the video sequence, observation tokens attend only to observation tokens, future tokens attend to both observation and future tokens, and no video token attends to action tokens. Action tokens attend to the observation tokens in Representation-Only learning, to all video tokens in Joint prediction, and to the conditioning video in IDM. Unless stated otherwise, LeanWAM keeps $\mathcal{S}_5=\{0,1,27,28,29\}$ and adds no parameters.

\paragraph{Sparse Routing Implementation.}
LeanWAM only changes which tokens each backbone layer processes and introduces no additional parameters. At each kept layer in $\mathcal{S}_5=\{0,1,27,28,29\}$, the layer processes the full token sequence in the same way as in the full-depth model, with the observation, future and action tokens attending to each other under the attention mask of each paradigm. At every other layer, the future tokens are removed from the sequence, and the layer is applied to the observation and action tokens only, with the attention mask restricted to these tokens. The hidden states of the future tokens are carried unchanged to the next kept layer. As a result, the observation and action tokens pass through all 30 layers, while the future tokens are updated only at the kept layers, using the same weights as the other tokens. The same routing is applied during training and inference. In Representation-Only, no future tokens are generated at inference, so inference is identical to that of the full-depth model.

\paragraph{Data Construction.}
Each training sample spans 33 control steps, with the model predicting a 32-step action chunk. The corresponding video sequence consists of 9 frames sampled at 4-step intervals (steps 0, 4, $\dots$, 32), where the first frame serves as the input observation and the remaining 8 frames serve as future prediction targets. The Wan2.2 VAE encodes these frames into 3 latent frames, comprising one observation latent and two future latents. For LIBERO, the agent-view and wrist-view images are resized to 224 $\times$ 224 and concatenated horizontally into a 224 $\times$ 448 composite frame. Actions are 7-dimensional, comprising a 6-DoF end-effector pose delta and a gripper command, while proprioceptive states are 8-dimensional. For RoboTwin 2.0, the head-view and two wrist-view images are combined into a 384 $\times$ 320 composite frame, with both actions and proprioceptive states being 14-dimensional. Language instructions are encoded using the Wan2.2 text encoder with a maximum sequence length of 128 tokens.

\paragraph{Training Setup.}
Video and actions are trained with flow matching under equal loss weights, using a time shift of 5.0 for video and 1.0 for actions at both training and inference. We use AdamW with $\beta=(0.9, 0.95)$, weight decay 0.01, and a peak learning rate of $10^{-4}$, with linear warm-up over the first 5\% of steps followed by cosine decay to 1\% of the peak. Gradients are clipped at a norm of 1.0, and training uses bf16 mixed precision. 
We train with a global batch size of 128 for 10 epochs (21{,}700 steps) on LIBERO~\cite{liu2023libero} and 1{,}024 for 5 epochs (29{,}355 steps) on RoboTwin 2.0~\cite{chen2025robotwin}, using 4 and 8 NVIDIA H200 GPUs, respectively.
In IDM, the future latents of the conditioning video are perturbed with noise with probability 0.5 during training. All results use the final checkpoint.

\paragraph{Evaluation Protocol.}
In simulation, We use 10 denoising steps for action generation, and for video generation when applicable. On LIBERO, we evaluate all 40 tasks across four suites, with 50 trials per task (2{,}000 episodes in total). The policy waits for the first 30 simulation steps and executes 10 actions between successive replanning steps. On RoboTwin 2.0, we evaluate 50 tasks under both clean and domain-randomized settings, with 100 episodes per task per setting and unseen language instructions. The policy executes 24 actions between successive replanning steps. We report success rates on both benchmarks, with separate results for the clean and randomized settings on RoboTwin 2.0. All evaluation settings follow Fast-WAM~\cite{yuan2026fast}.

\paragraph{Real-World Experiments.}
We conduct real-world experiments on a Franka Research 3 with a fixed external camera and a wrist camera, whose images are concatenated horizontally into a $480\times1280$ frame. Actions are 8-dimensional, covering the 7 arm joints and the gripper, and are predicted in 32-step chunks and executed at 15~Hz. We collect 200 demonstrations for each of the three tasks: Produce in Basket~(\textit{``Put the produce in the basket''}), Block Stack~(\textit{``Place the red block on top of the blue block.''}), and Bracket Flip~(\textit{``Turn the white plastic bracket upside down.''}). LeanWAM and the full-depth model are both initialized from Wan2.2-TI2V-5B~\cite{wan2025wan} for the video branch and following Fast-WAM~\cite{yuan2026fast} for the action expert, and are trained with the same data and settings for 30{,}000 steps with a global batch size of 1{,}024. Each model is evaluated over 25 trials per task, with the initial object positions varied across trials.

\paragraph{Analysis Experiments.}
All analyses in Sec.~3.1 of the main paper are conducted on LIBERO. The pretrained backbone denotes Wan2.2-TI2V-5B before WAM training, and the full-depth model denotes the model trained without routing in each paradigm.

\textit{Attention Between Tokens.} To examine where future tokens draw information from, we record the attention weights of each full-depth model and report the proportions of attention from future tokens allocated to observation tokens and future tokens, averaged over attention heads, layers, clips, and noise draws. For IDM, we analyze the video-generation branch.

\textit{Effect of Skipping a Single Layer.} To measure the contribution of each layer to future tokens, we have future tokens skip one layer at a time while keeping the model weights fixed. For each full-depth model and the pretrained backbone, we report the resulting video loss relative to the corresponding unskipped model, using the same clips, noise, and timesteps.

\textit{Readout of the Real Future Across Layers.} To examine at which depth tokens encode the real future, we fit a ridge regression readout at the input and after each backbone layer to predict the change in clean VAE latents from the observation frame to a future frame at each spatial location. We report $R^2$ on held-out episodes. The readout is computed for future tokens in the pretrained backbone, the full-depth model, and LeanWAM, and for observation tokens in the full-depth model only. For LeanWAM, the future-token readout is computed at the kept layers.

\begin{table*}[!ht]
\caption{Results on Fast-WAM, Joint-WAM, and IDM-WAM with LeanWAM~($K=5$).}
\label{tab:rt_pertask_fastwam}
\centering
\resizebox{\linewidth}{!}{
\begin{tabular}{l|ccc|ccc|ccc}
\toprule
\midrule
\multirow{2}{*}{\bf Task Name} & \bf Clean Success & \bf Random Success && \bf Clean Success & \bf Random Success && \bf Clean Success & \bf Random Success\\
&\multicolumn{2}{c}{\textit{Fast-WAM w/ LeanWAM}} && \multicolumn{2}{c}{\textit{Joint-WAM w/ LeanWAM}} && \multicolumn{2}{c}{\textit{IDM-WAM w/ LeanWAM}}\\
\midrule
adjust bottle & 100 & 99 && 100 & 99 && 100 & 100\\
beat block hammer & 99 & 97 && 100 & 97 && 99 & 98\\
blocks ranking rgb & 100 & 96 && 100 & 99 && 100 & 100\\
blocks ranking size & 90 & 94 && 96 & 95 && 90 & 88\\
click alarmclock & 100 & 99 && 100 & 100 && 100 & 100\\
click bell & 100 & 100 && 100 & 100 && 100 & 100\\
dump bin bigbin & 93 & 95 && 96 & 99 && 96 & 96\\
grab roller & 100 & 100 && 100 & 100 && 100 & 100\\
handover block & 96 & 94 && 89 & 92 && 89 & 93\\
handover mic & 100 & 100 && 99 & 100 && 100 & 99\\
lift pot & 100 & 100 && 100 & 100 && 100 & 100\\
move can pot & 95 & 99 && 93 & 99 && 88 & 97\\
move playingcard away & 100 & 100 && 100 & 100 && 100 & 100\\
move stapler pad & 91 & 87 && 88 & 77 && 84 & 81\\
hanging mug & 53 & 56 && 68 & 54 && 57 & 50\\
open laptop & 94 & 97 && 95 & 96 && 91 & 99\\
open microwave & 76 & 78 && 56 & 76 && 60 & 61\\
pick diverse bottles & 85 & 89 && 80 & 87 && 85 & 88\\
pick dual bottles & 100 & 97 && 97 & 99 && 99 & 100\\
place a2b left & 97 & 98 && 97 & 99 && 95 & 96\\
place a2b right & 98 & 95 && 97 & 96 && 96 & 95\\
place bread basket & 95 & 96 && 98 & 96 && 90 & 95\\
place bread skillet & 89 & 90 && 89 & 92 && 85 & 95\\
place can basket & 74 & 66 && 69 & 64 && 73 & 71\\
place cans plasticbox & 99 & 94 && 98 & 98 && 99 & 97\\
place container plate & 100 & 99 && 99 & 98 && 100 & 99\\
place dual shoes & 95 & 95 && 96 & 96 && 95 & 95\\
place empty cup & 99 & 99 && 98 & 100 && 99 & 100\\
place fan & 99 & 97 && 95 & 95 && 97 & 96\\
place burger fries & 96 & 99 && 98 & 98 && 95 & 97\\
place mouse pad & 96 & 96 && 93 & 96 && 97 & 94\\
place object basket & 83 & 76 && 86 & 70 && 90 & 74\\
place object scale & 91 & 91 && 94 & 96 && 94 & 97\\
place object stand & 97 & 98 && 95 & 95 && 92 & 94\\
place phone stand & 99 & 97 && 98 & 99 && 99 & 97\\
move pillbottle pad & 100 & 100 && 100 & 100 && 100 & 100\\
place shoe & 98 & 97 && 94 & 98 && 95 & 99\\
press stapler & 92 & 95 && 51 & 58 && 79 & 65\\
put bottles dustbin & 93 & 91 && 90 & 96 && 91 & 96\\
put object cabinet & 94 & 87 && 95 & 92 && 93 & 87\\
rotate qrcode & 92 & 87 && 91 & 86 && 84 & 81\\
scan object & 93 & 94 && 93 & 91 && 96 & 92\\
shake bottle & 100 & 100 && 100 & 100 && 100 & 100\\
shake bottle horizontally & 100 & 100 && 100 & 100 && 100 & 100\\
stack blocks three & 96 & 96 && 98 & 96 && 99 & 94\\
stack blocks two & 100 & 100 && 100 & 99 && 100 & 100\\
stack bowls three & 86 & 88 && 84 & 86 && 84 & 84\\
stack bowls two & 94 & 97 && 98 & 95 && 96 & 94\\
stamp seal & 91 & 96 && 94 & 95 && 90 & 95\\
turn switch & 61 & 69 && 56 & 69 && 67 & 66\\
\midrule
overall & 93.38 & 93.20 && 92.02 & 92.36 && 92.16 & 91.90\\
\midrule
\bottomrule
\end{tabular}
}
\end{table*}

\section{Limitations}
LeanWAM reduces the per-step training cost of WAMs across three paradigms while preserving their performance, and it does so without changing the training objective or the model architecture. Our experiments are conducted on Wan2.2-TI2V-5B, the backbone used by Fast-WAM. Due to limited computational resources, we have not evaluated LeanWAM on backbones of larger scales, which we leave to future work.

\section{Broader Impact}
Training WAMs requires substantial GPU resources, making the development and adaptation of WAMs computationally expensive. By reducing per-step training compute and peak memory usage, LeanWAM lowers the computational cost of training WAMs. As LeanWAM applies to the Representation-Only, Joint, and IDM paradigms without modifying the training objectives, it enables the exploration and comparison of a wider range of WAM designs under the same computational budget. These improvements can help make WAM training more accessible and facilitate the broader adoption of WAMs in robot learning.

\section{RoboTwin Per-Task Results}
We report the per-task success rates on RoboTwin 2.0 for LeanWAM applied to Fast-WAM, Joint-WAM and IDM-WAM in Table~\ref{tab:rt_pertask_fastwam}. Each task is evaluated over 100 episodes in both the clean and the randomized setting, and the average over the 50 tasks corresponds to the results in the main table.

\end{document}